%% file: main.tex
\documentclass[10pt,twocolumn,letterpaper]{article}
\usepackage[pagenumbers]{preprint}
\input{preamble}
\definecolor{linkblue}{rgb}{0.21,0.49,0.74}
\usepackage[pagebackref,breaklinks,colorlinks,allcolors=linkblue]{hyperref}
\def\paperID{}
\def\confName{}
\def\confYear{}

\title{Select, Don't Estimate: Cross-Modal Evidence for Correcting\\Misaligned LiDAR--Camera Fusion}
\input{authors}

\begin{document}
\maketitle
\input{sec/0_abstract}
\input{sec/1_intro}
\input{sec/2_related}
\input{sec/3_analysis}
\input{sec/4_method}
\input{sec/5_experiments}
\input{sec/6_conclusion}
{
    \small
    \bibliographystyle{ieeenat_fullname}
    \bibliography{main}
}
\end{document}

%% file: preamble.tex
\usepackage[T1]{fontenc}
\usepackage{tabularx}
\usepackage{multirow}
\newcommand{\ours}{PickAlign\xspace}
\newcommand{\degr}{\ensuremath{^\circ}}
\newcommand{\m}{\,m\xspace}
\newcommand{\tauq}{\tau_{q}}
\newcommand{\taug}{\tau_{g}}
\newcommand{\taud}{\tau_{\mathrm{dup}}}
\newcommand{\psync}{p_{\mathrm{sync}}}
\newcommand{\plag}{p_{\mathrm{lag}}}
\DeclareMathOperator*{\argmin}{arg\,min}
\DeclareMathOperator*{\median}{median}
\DeclareMathOperator*{\mean}{mean}
\setlist[itemize]{leftmargin=1.2em,itemsep=1pt,topsep=2pt,parsep=0pt}
\setlist[enumerate]{leftmargin=1.4em,itemsep=1pt,topsep=2pt,parsep=0pt}

%% file: authors.tex
\author{
Shencheng Zhou$^{1}$ \qquad Zhuoqun Zou$^{1}$ \qquad Quan Qian$^{1,2,3,*}$\\[2pt]
{\small $^{1}$School of Computer Engineering and Science, Shanghai University, Shanghai 200444, China}\\[-2pt]
{\small $^{2}$Center of Materials Informatics and Data Science, Materials Genome Institute, Shanghai University, Shanghai 200444, China}\\[-2pt]
{\small $^{3}$Key Laboratory of Silicate Cultural Relics Conservation (Shanghai University), Ministry of Education, China}\\
{\tt\small \{jaycezhou, zq\_zou, qqian\}@shu.edu.cn} \quad {\small $^{*}$Corresponding author}
}

%% file: sec/0_abstract.tex
\begin{abstract}
LiDAR--camera fusion detectors rely on accurate scan poses and synchronized sensors.
Pose errors may affect only some of the scans in a frame.
Registration recovers the relative poses between scans, but it cannot tell which scans are correctly placed.
Objects in the images can provide this information.
We find that the reliability of this object-level evidence depends on how it is used.
Used to estimate a 6-DoF pose, it shifts point clouds that were already correct, because detected boxes are noisy.
Used to compare a few candidates from registration, it picks the correct group of scans in more than 92\% of the multi-candidate frames at every spatial severity of MultiCorrupt.
We present \ours, which corrects spatial and temporal misalignment under one principle: continuous corrections come from scan registration or ego motion, and cross-modal evidence serves only for discrete selection.
In space, \ours selects one group of mutually consistent scans as the reference and corrects the remaining scans.
In time, it jointly infers whether the LiDAR and each of the six cameras are late, compensates the late point cloud with ego poses, and masks late cameras.
\ours requires no training and keeps the detector weights fixed.
Under the most severe spatial misalignment, it restores the mAP of MV2DFusion and BEVFusion from 48.7 and 28.2 to 71.4 and 64.7, close to the 73.0 and 68.5 on clean data.
Under the most severe temporal misalignment, the mAP rises from 35.5 and 30.0 to 52.8 and 46.9.
Clean accuracy is preserved.
\end{abstract}

%% file: sec/1_intro.tex
\section{Introduction}
\label{sec:intro}

\begin{figure}[t]
\centering
\includegraphics[width=\linewidth]{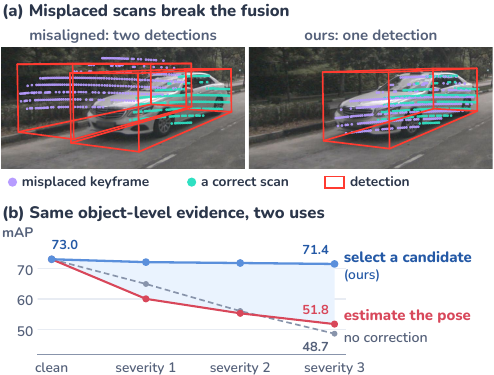}
\caption{\textbf{Effect of misalignment and our finding.}
(a)~Spatial severity~3 with MV2DFusion. Eight of the ten scans are misplaced, including the keyframe. Purple and green points on the car come from the keyframe and one correct scan. Misalignment yields two detections of the same car, and correction leaves one.
(b)~Estimating a 6-DoF pose from object-level evidence gives a lower mAP than no correction at severities 1 and 2. Selecting a candidate with the same evidence stays close to clean accuracy. Both variants run only when the scans form multiple groups.}
\label{fig:teaser}
\end{figure}

Fusing cameras and LiDAR is the mainstream approach to 3D object detection in autonomous driving.
Detectors usually stack the keyframe scan with several past sweeps and fuse the result with multi-view images, assuming accurate scan poses and synchronized sensors.

Both assumptions can fail on a real vehicle.
On-vehicle logs from high-load scenes show LiDAR or camera data arriving one frame late~\cite{fan2025staleness}. In their controlled test, a camera delay of 0.1\,s reduces the F1 score of pedestrian detection from 28.2\% to 6.3\%.
A timestamp assigned only when the data reach the on-board computer~\cite{yu2023benchmarking} does not reflect the earlier delay.
Scan poses can also be wrong.
Every scan must be compensated for ego-motion, and the uncompensated error of a 10\,Hz LiDAR at 72\,km/h reaches 2\m~\cite{li2025cats}.
Compensation relies on localization and timestamps and is done per scan, so the errors can differ within a frame, and the keyframe can be wrong as well.
At the highest severity level of MultiCorrupt~\cite{beemelmanns2024multicorrupt}, spatial misalignment reduces the mAP of MV2DFusion from 73.0 to 48.7 (\cref{fig:teaser}a), and temporal misalignment to 35.5.

The difficulty of spatial misalignment lies in choosing the reference.
Registration recovers precise relative poses between scans, but does not say which scan to trust.
If the keyframe is the reference, its error propagates to all other scans.
If the largest consistent group is the reference, the result is wrong when misplaced scans form that group.

Existing methods do not resolve this question.
Training with misaligned data or learning a feature alignment module, as in GraphBEV~\cite{song2024graphbev}, requires retraining the detector. In our experiments, MV2DFusion fine-tuned on misaligned data reaches only 57.3 mAP at the highest spatial severity.
Online calibration, as in BEVCalib~\cite{yuan2025bevcalib}, estimates a single LiDAR--camera extrinsic matrix, which cannot represent errors that differ between scans.
Methods that compensate for the time offset between sensors, such as AsyncBEV~\cite{wang2026asyncbev}, require training and reliable timestamps.

Objects in the images provide a reference outside the scans.
The most direct use is to adjust the pose of the point cloud until the projected 3D boxes coincide with the 2D boxes in the images.
We find that estimating a 6-DoF pose in this way is unreliable. The mAP is only 60.1, 55.3, and 51.8 at the three spatial severities.
The boxes carry localization noise, and the optimization moves the entire point cloud to fit it. Accuracy drops even from the correct pose (\cref{sec:est}).

The same object-level evidence gives a very different result when it is used for selection.
When it only picks one of a few candidate poses, the mAP reaches 72.0, 71.7, and 71.4, close to the 73.0 on clean data (\cref{fig:teaser}b).
Selection only has to rank the candidates and does not have to recover a precise pose from noisy boxes.
This suggests a division of labor. Continuous corrections come from scan registration or ego motion, and cross-modal evidence only selects among a few discrete hypotheses.

We implement this scheme in a method called \ours.
In space, it selects the correct group of scans. Mutually consistent scans form a group, each group defines the hypothesis that it is correct, and objects in the images select one. With registration and grouping fixed, choosing the largest group gives an mAP of 46.4 on MV2DFusion at spatial severity 3, and image-based selection gives 71.4.
In time, it selects the late sensors. We combine the states of the LiDAR and six cameras into 128 joint states and infer the late sensors with cross-modal evidence.
Our contributions are:
\begin{enumerate}
\item We find that the reliability of object-level cross-modal evidence depends on how it is used. Estimating a 6-DoF pose for every clean frame reduces the mAP from 73.0 to 61.1. Selection finds the correct group of scans in more than 92\% of the multi-candidate frames, for both detectors and all three spatial severities.
\item We propose a correction principle for both space and time: continuous corrections come from scan registration or ego motion, and cross-modal evidence is used only for discrete selection. Two problems usually treated separately become choices from a finite set of hypotheses.
\item We implement this principle as \ours, a training-free correction module for already trained detectors. On two detectors, it almost eliminates the accuracy loss from spatial misalignment in MultiCorrupt and improves the mAP by 17.3 and 16.9 at the highest temporal severity. It also helps a model fine-tuned for misalignment.
\end{enumerate}

%% file: sec/2_related.tex
\section{Related Work}
\label{sec:related}

\textbf{Robust fusion detection.}
Fusion detectors combine modalities through point-wise projection~\cite{vora2020pointpainting}, attention~\cite{bai2022transfusion}, 3D position encoding~\cite{yan2023cmt}, bird's-eye view~\cite{liu2023bevfusion}, or object queries~\cite{wang2024mv2dfusion}.
Attention does not remove the effect of misalignment. The mAP of TransFusion falls from 66.9 to 33.4 when half of the LiDAR frames are replaced by the previous one~\cite{yu2023benchmarking}.
nuScenes-C~\cite{dong2023nuscenesc} and MultiCorrupt~\cite{beemelmanns2024multicorrupt} both include spatial and temporal misalignment.
Most methods improve robustness through training. MetaBEV~\cite{ge2023metabev}, UniBEV~\cite{wang2024unibev}, and MoME~\cite{park2025mome} mainly target missing or failed sensors.
GraphBEV~\cite{song2024graphbev}, GraphBEV++~\cite{song2026graphbevpp}, and Look Before You Fuse~\cite{li2026look} learn to correct feature misalignment caused by calibration errors.
BFR~\cite{thai2026repair} freezes the detector and trains only a repair module, but assumes correct calibration and timing, the assumption that fails in our setting.

\textbf{Calibration and pose correction.}
CalibNet~\cite{iyer2018calibnet} and BEVCalib~\cite{yuan2025bevcalib} predict a correction to the LiDAR--camera extrinsics with a network.
SynCalib~\cite{zhu2026syncalib} points out that, with a single sensor setup in the training data, the network tends to memorize the distribution of projections instead of learning alignment.
Ma and Yan~\cite{ma2026auditing} observe that the edge-alignment methods they test often drift from correct extrinsics.
CalibSwitch~\cite{zhang2026calibswitch} chooses between a new network estimate and the previous extrinsics, and MiCaDe~\cite{sgaravatti2026micade} monitors changes in the extrinsics through the matching error between 3D and 2D boxes, without correcting them.
A single extrinsic transform cannot remove errors that differ between scans.
Registration recovers the relative poses between scans~\cite{chen1992icp,vizzo2023kissicp}, but does not determine which scans are correctly placed.
CoAlign~\cite{lu2023coalign} corrects pose errors in collaborative perception with the ego pose as a fixed reference.
Our keyframe itself can be misplaced, so each group of consistent scans is a candidate reference, and the matching error between 3D and 2D boxes selects one.

\textbf{Temporal misalignment.}
Fan~\etal~\cite{fan2025staleness} feed the time offset of each point relative to the camera as an input feature, and AsyncBEV~\cite{wang2026asyncbev} estimates feature displacement from a known offset. Both need training and an accurate offset. AsyncBEV assigns one shared timestamp to all six cameras.
TimeAlign~\cite{song2024timealign} predicts current LiDAR features from past frames and handles only a late LiDAR.
AION~\cite{shahriar2026aion} detects misalignment from cross-modal similarity without timestamps, but neither identifies nor corrects the late sensor.
Its AUROC on nuScenes is about 0.98 when one modality is frozen but 0.098 when both are, because the outdated data still agree.
Our joint state combines evidence within and across sensors and identifies each late sensor.

%% file: sec/3_analysis.tex
\section{Estimation or Selection?}
\label{sec:analysis}

\subsection{Problem Definition}
\label{sec:def}
At frame $t$, the detector receives a keyframe scan ($i=0$), up to nine past sweeps ($i=1,\ldots,N$), and six camera images.
The pose $S_i$ provided by the dataset transforms scan $i$ into the keyframe coordinates, with $S_0=I$.

\textbf{Spatial misalignment.}
Each scan may independently undergo an unknown rigid perturbation $P_i$, so that the detector reads
\begin{equation}
x'_i = P_i\, x_i, \qquad P_i \in SE(3).
\label{eq:perturb}
\end{equation}
Unperturbed scans have $P_i=I$, and we call the others \emph{misplaced}.
The nominal poses $S_i$ and the camera extrinsics stay the same, and the system does not know which scans are misplaced.
The goal is a correction $C_i\approx P_i^{-1}$ for each scan.
We study perturbations that differ between scans. An error that all scans share in the keyframe coordinates is a matter of extrinsic calibration.

\textbf{Temporal misalignment.}
The LiDAR or any camera may output the previous frame with the current timestamp.
We write $k_m\in\{0,1\}$ for whether sensor $m$ is current (0) or late (1), and infer all seven states from the data.

\subsection{Cross-Modal Evidence for Estimation}
\label{sec:est}
We first test direct pose estimation on MV2DFusion. We match projected 3D boxes to 2D boxes of the same class with the Hungarian algorithm and optimize a 6-DoF pose that minimizes the center distance of the matched boxes under a robust soft-L1 loss. The boxes are matched again in each of up to five rounds.

\textbf{From misaligned point clouds.}
We register all scans to the keyframe as in \cref{sec:spatial} and then estimate the pose of the whole frame. The 3D boxes are detected once and move rigidly with the pose.
The mAP is 60.1, 55.3, and 51.8 at spatial severities 1, 2, and 3, and selection with the same box sources and matching rule gives 72.0, 71.7, and 71.4.

\textbf{From corrected point clouds.}
The pose is now essentially correct, yet estimation still hurts.
We force the estimation on every clean frame, including those with a single group. The median keyframe pose error grows from 0 to 0.62\degr{} and 0.24\m, the 90th percentile reaches 3.19\degr{} and 1.87\m, and the mAP drops from 73.0 to 61.1.
At the three spatial severities, estimation after correction with the selected candidate also lowers the mAP by about 11.

The second experiment starts from the correct pose, so the error comes from the objective itself.
Even at the correct pose, the centers of projected 3D boxes and 2D boxes do not coincide exactly, and the optimization shrinks this distance by moving the entire point cloud away from the true pose.
Among 300 random clean frames, 273 yield a valid estimate. In 95\% of them, the optimized cost is lower than the cost at the true pose.

\textbf{Learned calibration.}
BEVCalib~\cite{yuan2025bevcalib} predicts a correction to the extrinsics. Its median error is 0.21\degr{} and 0.06\m on clean data, and 3.6\degr{} and 2.06\m when the keyframe is perturbed by 5.15\degr{} and 2\m. Its output stays close to the fixed extrinsics of the dataset, so it cannot correct a misplaced scan. The predicted translation barely follows the point cloud, with a response ratio of $-0.01$, where 1 means full response.
With BEVCalib, the detection mAP is 65.3, 57.6, and 51.2 at the three spatial severities.

\subsection{Cross-Modal Evidence for Selection}
\label{sec:sel}
The same evidence becomes reliable when it only compares a few candidates.
We group the scans of each frame by pose and compare the box center distance under the hypothesis that each group is correct (\cref{sec:spatial}).
\Cref{tab:selection} reports the selection accuracy, where the correct group is the one with the smallest average perturbation, measured as $\sqrt{(\Delta\theta/0.6\degr)^2+(\Delta t/0.5\,\mathrm{m})^2}$. Frames without any valid match count as errors.

\begin{table}[t]
\centering
\footnotesize\setlength{\tabcolsep}{3pt}
\begin{tabular*}{\linewidth}{@{\extracolsep{\fill}}lrcc@{}}
\toprule
Condition & Frames & MV2DFusion & BEVFusion \\
\midrule
Spatial, severity 1 & 5,173 & 96.2\% & 93.7\% \\
Spatial, severity 2 & 5,837 & 95.9\% & 93.0\% \\
Spatial, severity 3 & 5,791 & 96.1\% & 92.9\% \\
\midrule
Magnitude 1\m & 5,837 & 94.6\% & 91.1\% \\
Magnitude 0.5\m & 5,798 & 91.1\% & 85.3\% \\
Magnitude 0.25\m & 493 & 52.3\% & 49.1\% \\
\bottomrule
\end{tabular*}
\caption{\textbf{Selection accuracy.} Only frames with multiple groups are counted. The last three rows keep the misplaced scans of severity 2 and reduce both translation and rotation (\cref{sec:setup}).}
\label{tab:selection}
\end{table}

Selection becomes harder as the misalignment shrinks and the candidates move closer.
When the translation decreases from 2\m to 0.5\m, the accuracy with MV2DFusion falls from 95.9\% to 91.1\%.
At 0.25\m, the error is below the grouping threshold, and only 8.2\% of the frames form multiple groups. The accuracy on these frames is 52.3\%.

\textbf{Why selection is reliable.}
Estimation requires the minimum of the matching cost to lie exactly at the correct pose. Selection only requires the correct candidate to cost less than the others, with a larger margin for single-scan groups (\cref{sec:spatial}).
At severities 1, 2, and 3, even the wrong candidate with the smallest box distance exceeds the correct one by 52, 65, and 82 pixels (MV2DFusion, median over frames where both have matches).
The pose is also more accurate. On the 6,014 frames of severity 3 with known perturbations, the median keyframe pose error is 0.05\degr{} and 0.05\m after selection and 1.38\degr{} and 0.76\m after direct estimation.

\textbf{Effect of the keyframe.}
At severities 1, 2, and 3, the accuracy with MV2DFusion is 96.2\%, 96.2\%, and 96.9\% when the keyframe group is correct, and 96.3\%, 95.6\%, and 95.6\% when it is wrong.
If the keyframe group is trusted unless another is clearly better, the latter accuracy falls to 53.5\%, 58.9\%, and 64.6\%.

\textbf{Correction principle.}
These results lead to one principle: \emph{continuous corrections come from scan registration or ego motion, and cross-modal evidence only selects among a few discrete hypotheses.}
We apply it in space and time.
In space, registration between LiDAR scans gives precise relative poses, and cross-modal evidence decides which group of scans is correctly placed. A candidate without support from other scans needs stronger cross-modal evidence.
In time, comparing adjacent frames rules out some states but does not determine on its own whether a sensor is late. Cross-modal evidence adds the relative lag between sensors.
Once the LiDAR is found to be late, the ego poses provide the displacement needed to compensate the point cloud.

%% file: sec/4_method.tex
\section{Method}
\label{sec:method}

\begin{figure*}[t]
\centering
\includegraphics[width=\textwidth]{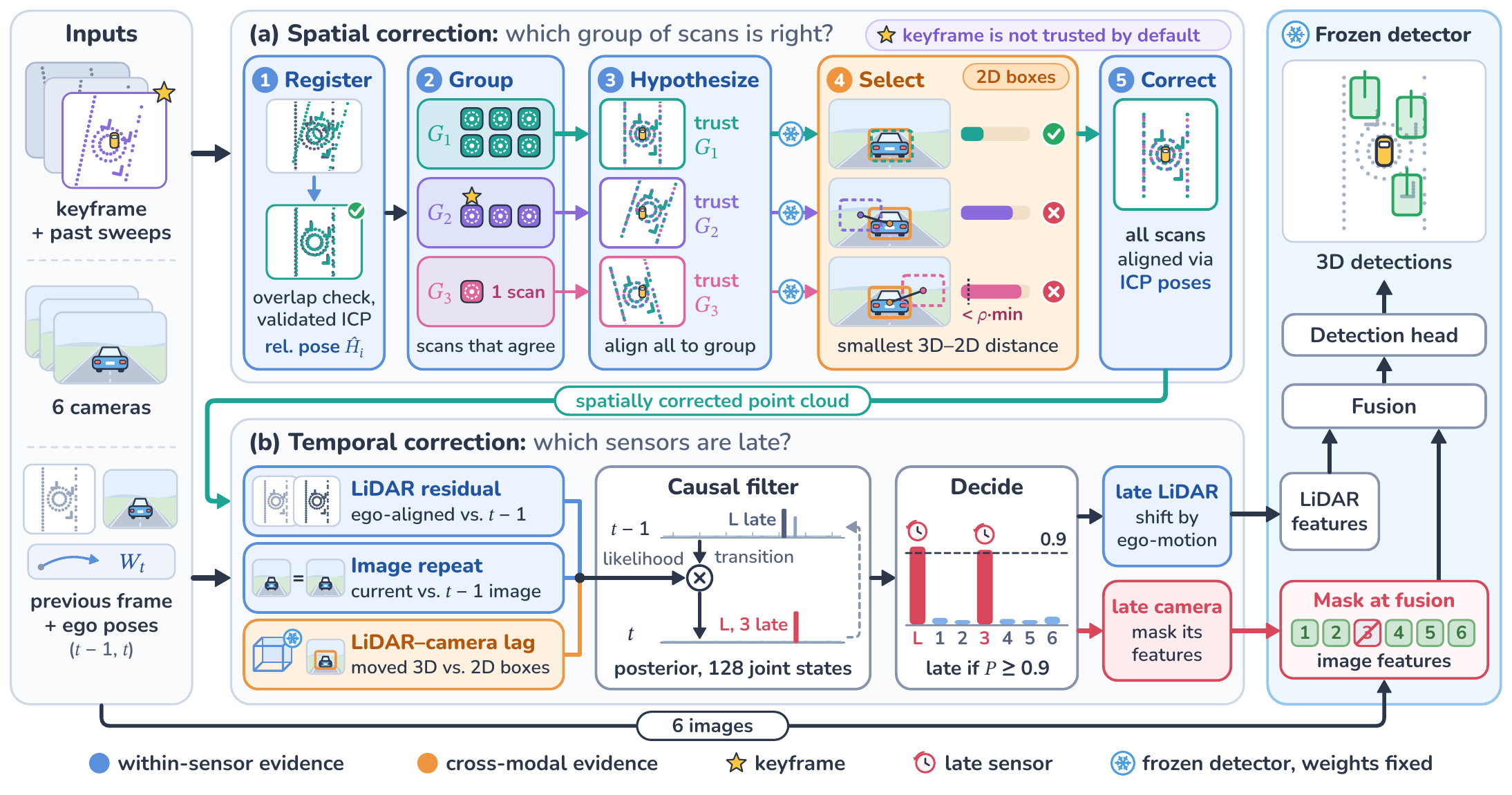}
\caption{\textbf{Overview of \ours.} Blue marks within-sensor evidence and orange marks cross-modal evidence, which is used only for discrete selection and never provides the value of a correction.
(a)~Spatial correction. Each group of consistent scans defines a hypothesis under which all scans are aligned. The frozen detector (snowflake) outputs 3D boxes for each hypothesis, and the hypothesis whose projected boxes lie closest to the 2D boxes is selected. A single-scan group such as $G_3$ needs a much smaller distance to override a multi-scan group. Here the keyframe (star) belongs to the wrong group $G_2$, and $G_1$ is selected.
(b)~Temporal correction. A causal filter combines the previous posterior with three observations, updates 128 joint states, and decides which sensors are late (clock). A late point cloud is compensated before the detector, and a late camera is masked at fusion.}
\label{fig:overview}
\end{figure*}

Both corrections in \ours choose among a finite set of hypotheses with cross-modal evidence, and registration or ego poses provide the value of the correction (\cref{fig:overview}).
Each frame is corrected first in space and then in time.

\subsection{Spatial Correction}
\label{sec:spatial}

\textbf{Quick check.}
Most clean scans need no registration.
We transform scan $i$ into the keyframe coordinates with its nominal pose and compute its overlap $q_i$ with the keyframe, defined as the fraction of points whose nearest neighbor is closer than 0.3\m. We keep points at horizontal distances of 3 to 60\m and downsample them with 0.4\m voxels.
A scan with $q_i\geq\tauq$ is considered consistent with the keyframe, and we set $\hat H_i=I$.

\textbf{Registration and validation.}
For each remaining scan, we split the points randomly into two halves.
One half is used for point-to-plane ICP~\cite{chen1992icp}, which gives the relative pose $\hat H_i$ from the nominal position to the keyframe.
The other half is held out and measures how much the registration increases the overlap.
We accept $\hat H_i$ if the gain reaches $\taug$ and set $\hat H_i=I$ otherwise, which rejects wrong registrations in adverse weather.
The relative pose contains the perturbations of both scans:
\begin{equation}
\hat H_i \approx P_0 \, S_i \, P_i^{-1} \, S_i^{-1}.
\label{eq:relpose}
\end{equation}
Therefore, $\hat H_i$ shows whether scan $i$ agrees with the keyframe, but not which of the two is misplaced.

\textbf{Grouping.}
Two scans are consistent if their relative poses differ by less than 0.5\m and 0.6\degr.
Scans consistent with the keyframe form one group, and connected components of the remaining scans form the others. With a single group, no correction is applied.

\textbf{Group hypotheses.}
Otherwise, each group $G_a$ defines the hypothesis that its scans are unperturbed.
The average relative pose of the group then gives the perturbation of the keyframe and the corrections of all other scans:
\begin{equation}
\bar H_a = \mean_{j \in G_a} \hat H_j, \qquad
\tilde C_i^{(a)} = S_i^{-1} \, \bar H_a^{-1} \, \hat H_i \, S_i,
\label{eq:hypothesis}
\end{equation}
where $\hat H_0=I$, and $\bar H_a=I$ if the keyframe belongs to $G_a$.
Scans in $G_a$ stay unchanged. For every other group, the final $C_i^{(a)}$ is the average of $\tilde C_i^{(a)}$ over the group, which reduces registration error.
Rotations are averaged under the chordal distance and translations arithmetically.

\textbf{Cross-modal selection.}
Every hypothesis aligns the scans with each other, but a wrong one shifts the entire point cloud, and the projected 3D boxes move away from the objects in the images.
For each hypothesis $a$, we obtain 3D boxes from the corrected point cloud, project them into the six images, and match them to 2D boxes of the same class with the Hungarian algorithm (center distance of at most 250 pixels).
Let $M(a)$ be the matches over all six images, and let $u$ and $v$ be the centers of the projected boxes and the 2D boxes.
Among groups with at least two scans, we select the hypothesis with the smallest median distance:
\begin{equation}
a^{*} = \argmin_{a:\,|G_a| \ge 2} \; \median_{(p,q) \in M(a)} \bigl\| u_p^{(a)} - v_q \bigr\|_2 .
\label{eq:select}
\end{equation}
The value of the correction comes entirely from LiDAR registration and contains no localization noise from the boxes.
Hypotheses without a valid match are excluded. If none remains, no correction is applied.

\textbf{Single-scan groups.}
A group with a single scan has no support from other scans and needs stronger cross-modal evidence.
It is selected only if its median distance is below $\rho$ times the minimum over the multi-scan groups. Among several qualifying groups, or without any valid multi-scan group, we take the single-scan group with the smallest distance.

\textbf{Applying the correction.}
We apply $C_i^{(a^*)}$ in the coordinates of each scan, before removing points near the ego vehicle, and merge the scans with their nominal poses. If the points near the ego vehicle were removed first, the removed region would shift with the misalignment.

\subsection{Temporal Correction}
\label{sec:temporal}

\textbf{State.}
The temporal state of a frame is $s=(k_L,k_1,\ldots,k_6)$ for the LiDAR and the six cameras.
Each component is 0 (current) or 1 (late), which gives 128 combinations.
A single sensor cannot determine its state, because the content advances by one frame whether two consecutive frames are both current or both late.
We combine three observations.

\textbf{LiDAR residual between frames.}
For each pair of states $(a,b)$ of the previous and current frames, we align the two point clouds with the ego poses of the corresponding times and compute a truncated mean nearest-neighbor distance:
\begin{equation}
\begin{aligned}
\delta_{ab}(x) &= \min_{y \in X_{t-1}} \bigl\| W_{t-1-a}^{-1} W_{t-b}\, x - y \bigr\|_2, \\
e_{ab} &= \frac{1}{|X_t|} \sum_{x \in X_t} \min\bigl( \delta_{ab}(x),\, 1\,\mathrm{m} \bigr),
\end{aligned}
\label{eq:residual}
\end{equation}
where $X$ is the keyframe point cloud after spatial correction and $W$ is the nominal LiDAR-to-world pose.
The likelihood $L_L(a,b)$ is the ratio between the residual distributions of aligned and unaligned clean data.
The pair $(0,1)$ means that the current frame repeats the previous one. It is supported if the residual is below $\taud$ and ruled out otherwise. If the two point clouds are identical, only $(0,1)$ is kept.

\textbf{Image repetition.}
For each camera, if the current image is identical to the previous one, the likelihood $L_c$ supports only $(0,1)$. Otherwise, $(0,1)$ is ruled out and the other pairs are treated equally.

\textbf{Relative lag between LiDAR and camera.}
For each camera, the relative lag $r=k_L-k_c$ is 0, $+1$, or $-1$.
For each $r$, we move the 3D boxes according to the ego poses of the corresponding times and the object velocities detected in the previous frame, project them into the image, and compute the median center distance $d_{c,r}$ to the matched 2D boxes.
The likelihood is the ratio of two distance distributions on clean data,
\begin{equation}
\Lambda_c(r) = \psync(d_{c,r}) \,/\, \plag(d_{c,r}),
\label{eq:lag}
\end{equation}
where $\psync$ and $\plag$ are the distributions under a correct and a wrong temporal hypothesis.
The first two observations come from within each sensor, and the third links the seven sensors.
If the LiDAR and a camera are both late, then $r=0$ and the pair looks consistent. The other cameras and the past frames help to resolve this case.
Without a match under any $r$, we set $\Lambda_c(r)=1$ for all $r$.
Each 3D box takes the velocity of the nearest box in the previous frame within 2\m, and zero otherwise.
If only some values of $r$ lack a match, their distance is set to 250 pixels.

\textbf{Causal filter.}
A Bayesian filter combines the three observations frame by frame:
\begin{equation}
\begin{aligned}
P(s_t \mid z_{1:t}) \propto{}& \prod_{c=1}^{6} \Lambda_c(k_L^t - k_c^t) \sum_{s_{t-1}} P(s_{t-1} \mid z_{1:t-1}) \\
& \times \prod_{m} A(k_m^{t-1}, k_m^t)\, L_m(k_m^{t-1}, k_m^t).
\end{aligned}
\label{eq:filter}
\end{equation}
The transition $A$ keeps the state of each sensor with probability 0.8, and the filter is computed exactly over the 128 states. In the first frame, each sensor is late with probability 0.1.
Below an ego speed of 1\,m/s, the hypotheses are hard to distinguish. Only the transition is applied, and no sensor is declared late.

\textbf{Decision and compensation.}
A sensor is declared late when its marginal probability of being late reaches 0.9.
A late point cloud, including its past sweeps, is moved to the current time by the ego-motion $W_t^{-1} W_{t-1}$, and a late camera is masked at fusion.

\subsection{Parameters and Integration}
\label{sec:param}

\textbf{Parameters.}
The thresholds $\tauq$, $\taug$, $\taud$ and all likelihood distributions are obtained from clean data.
On 30 training scenes, $\tauq$ is the 1st percentile of the scan overlap, $\taug$ is the 99th percentile of the registration gain, and $\taud$ is the 99th percentile of the residual between adjacent scans after motion compensation. The LiDAR residual distributions come from the same scenes. All distributions are Gaussian kernel density estimates. Likelihood ratios are clipped to $[10^{-6},10^{6}]$, and a pair that is ruled out receives $10^{-6}$.
The distance distributions $\psync$ and $\plag$ depend on the detector and are calibrated once per detector on clean data from 30 development scenes.
We set $\rho=1/3$ by the selection accuracy on the same development scenes under spatial misalignment, including the case where scans have different errors.
Both detectors share all other constants.

\textbf{Integration.}
\ours needs 3D boxes from the detector and a set of 2D boxes.
For selection, the 3D boxes are the proposals of the LiDAR branch in MV2DFusion and the outputs of the full network in BEVFusion.
MV2DFusion has a built-in 2D detector. For BEVFusion, we use Faster R-CNN~\cite{ren2015fasterrcnn} (MobileNetV3-Large) pre-trained on COCO~\cite{lin2014coco}, without fine-tuning. We use the six classes shared by COCO and nuScenes: pedestrian, bicycle, car, motorcycle, bus, and truck.
Boxes are matched within the same class, except that temporal matching with MV2DFusion ignores the class.
Masking a camera removes its image queries and their attention in MV2DFusion and zeros its image features in BEVFusion. \Cref{tab:integration} summarizes these choices.

\begin{table}[t]
\centering
\footnotesize\setlength{\tabcolsep}{3pt}
\begin{tabularx}{\linewidth}{@{}l>{\raggedright\arraybackslash}X>{\raggedright\arraybackslash}X@{}}
\toprule
 & MV2DFusion & BEVFusion \\
\midrule
3D boxes for selection & proposals of the LiDAR branch & outputs of the full network \\
2D boxes & built-in 2D detector & Faster R-CNN trained on COCO \\
Matching (space) & same class & same class \\
Matching (time) & any class & same class \\
Masking a late camera & remove its image queries and mask its attention & set its image features to zero \\
\bottomrule
\end{tabularx}
\caption{\textbf{Integration into the two detectors.}}
\label{tab:integration}
\end{table}

%% file: sec/5_experiments.tex
\section{Experiments}
\label{sec:exp}

\subsection{Setup}
\label{sec:setup}

\textbf{Data and benchmark.}
We evaluate on the 150 validation scenes (6,019 frames) of nuScenes~\cite{caesar2020nuscenes}.
Our main benchmark, MultiCorrupt~\cite{beemelmanns2024multicorrupt}, contains ten corruptions with three severities each.
Its public code generates the two types of misalignment as follows.
\emph{Spatial}: the keyframe and each past sweep are perturbed independently with probability 20\%, 40\%, and 60\% at severities 1, 2, and 3. A perturbed scan is rotated in its own coordinates by 1\degr, 2\degr, and 3\degr{} around each of the three axes and translated by 2\m along the $x$ axis.
\emph{Temporal}: with the same probabilities, the LiDAR and each camera are replaced by the content of the previous keyframe, about 0.5\,s earlier. Several late frames often occur in a row. Past sweeps are replaced together with the keyframe scan when both frames have the same number of sweeps.
Neither changes the nominal poses or the timestamps.

\textbf{Misalignment magnitude.}
The translation in MultiCorrupt is fixed at 2\m.
For smaller errors, we keep exactly the misplaced scans of spatial severity 2 and reduce the perturbation to 0.25\degr, 0.5\degr, and 1\degr{} per axis with 0.25\m, 0.5\m, and 1\m of translation.
MultiCorrupt applies the same perturbation to all misplaced scans. We also test errors that differ between scans at 0.5\m, 1\m, and 2\m, with the same misplaced scans and perturbation size but a random direction for each scan.

\textbf{Metrics.}
We report mAP, NDS, and the Resistance Ability (RA) of MultiCorrupt.
RA is the NDS under corruption divided by the clean NDS of the same model, averaged over the three severities. mRA is the average over the ten corruptions.
Confidence intervals use 200 paired bootstrap samples over scenes.

\textbf{Detectors.}
We test MV2DFusion~\cite{wang2024mv2dfusion} (ResNet-50) and BEVFusion~\cite{liu2023bevfusion} (Swin-T, 0.075\m voxels) with their public weights and without fine-tuning.

\textbf{Compared methods.}
The leaderboard results in \cref{tab:main} are the official MultiCorrupt numbers, and those of SB-BEVFusion are converted from the NDS in its paper. We also re-test BEVFusion with the official weights.
On MV2DFusion, we compare four approaches.
(1)~\emph{Misalignment augmentation} fine-tunes the public weights on the nuScenes training set for two epochs, including the LiDAR backbone, with both types of misalignment applied at the probabilities and magnitudes of MultiCorrupt.
(2)~\emph{KISS-ICP}~\cite{vizzo2023kissicp} estimates the scan poses from LiDAR alone. We test two references: the keyframe, and the scan that agrees with the most other scans (majority). Both ignore deviations below our grouping threshold of 0.5\m and 0.6\degr.
(3)~\emph{Box optimization} is the pose estimation from misaligned point clouds in \cref{sec:est}.
(4)~\emph{ICP + BEVCalib}~\cite{yuan2025bevcalib} uses our registration to the keyframe and then the public weights of BEVCalib to estimate one correction for the whole frame. Like \ours, (3) and (4) run only with multiple groups.

\textbf{Implementation details.}
All thresholds and distributions stay fixed across test conditions.
$\psync$, $\plag$, and $\rho$ are determined on 30 development scenes of the validation set. Excluding these scenes from the evaluation changes the spatial and temporal RA of \ours by at most 0.004, and the selection accuracy stays above 92\% at all three spatial severities, on both detectors.
Runtime is the median over 200 frames and three runs on one NVIDIA H20 with nine CPU threads.

\subsection{Main Results}
\label{sec:main}

\begin{table}[t]
\centering
\footnotesize\setlength{\tabcolsep}{3pt}
\begin{tabular*}{\linewidth}{@{\extracolsep{\fill}}lccccc@{}}
\toprule
Method & NDS & Spatial & Temporal & Other 8 & mRA \\
\midrule
DeepInteraction~\cite{yang2022deepinteraction} & 0.691 & 0.731 & 0.768 & 0.806 & 0.795 \\
TransFusion~\cite{bai2022transfusion} & 0.708 & 0.685 & 0.777 & 0.847 & 0.824 \\
IS-Fusion~\cite{yin2024isfusion} & 0.737 & 0.715 & 0.771 & 0.846 & 0.826 \\
BEVFusion~\cite{liu2023bevfusion} (official) & 0.714 & 0.705 & 0.742 & 0.856 & 0.830 \\
SparseFusion~\cite{xie2023sparsefusion} & 0.732 & 0.714 & 0.777 & 0.856 & 0.834 \\
UniBEV~\cite{wang2024unibev} & 0.678 & 0.753 & 0.788 & 0.866 & 0.847 \\
MoME~\cite{park2025mome} & 0.735 & 0.788 & 0.786 & 0.873 & 0.856 \\
MEFormer~\cite{cha2024meformer} & 0.739 & 0.796 & 0.787 & 0.872 & 0.856 \\
CMT~\cite{yan2023cmt} & 0.729 & 0.809 & 0.788 & 0.881 & 0.865 \\
SB-BEVFusion~\cite{essl2026sbbevfusion} & 0.697 & 0.738 & 0.783 & -- & -- \\
\midrule
BEVFusion (re-tested) & 0.713 & 0.718 & 0.775 & \textbf{0.856} & 0.834 \\
\quad\textbf{+ \ours} & 0.713 & \textbf{0.981} & \textbf{0.874} & 0.855 & \textbf{0.870} \\
\midrule
MV2DFusion~\cite{wang2024mv2dfusion} & 0.748 & 0.837 & 0.800 & 0.894 & 0.879 \\
\quad\textbf{+ \ours} & 0.748 & \textbf{0.991} & \textbf{0.893} & \textbf{0.895} & \textbf{0.904} \\
MV2DFusion (aug.) & 0.745 & 0.901 & 0.828 & 0.893 & 0.888 \\
\quad\textbf{+ \ours} & 0.745 & \textbf{0.996} & \textbf{0.902} & \textbf{0.894} & \textbf{0.905} \\
\bottomrule
\end{tabular*}
\caption{\textbf{Results on MultiCorrupt.} NDS is measured on clean data. All other columns are RA (higher is better). ``Other 8'' averages the remaining eight corruptions, and ``aug.'' denotes misalignment augmentation. Bold marks the better result with and without \ours.}
\label{tab:main}
\end{table}

\begin{figure}[t]
\centering
\includegraphics[width=\linewidth]{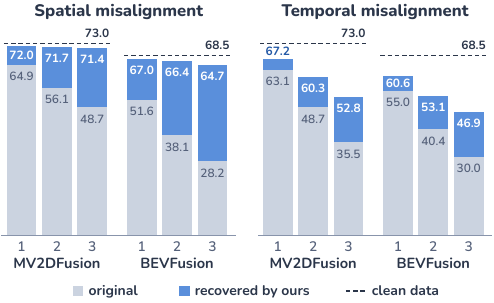}
\caption{\textbf{mAP under both types of misalignment.} The bars show severities 1 to 3. Gray is the original model and blue is the part recovered by \ours. Numbers give the mAP before and after correction, and dashed lines mark clean data.}
\label{fig:accuracy}
\end{figure}

\textbf{Both types of misalignment.}
\ours raises the spatial RA of MV2DFusion from 0.837 to 0.991 and that of BEVFusion from 0.718 to 0.981 (\cref{tab:main}). The 95\% confidence intervals of the gains are 0.146--0.164 and 0.253--0.276.
The gap in spatial RA between the two detectors shrinks from about 0.12 to about 0.01. Their difference in robustness to spatial misalignment largely disappears.
The temporal RA rises from 0.800 and 0.775 to 0.893 and 0.874, with confidence intervals of 0.081--0.107 and 0.087--0.112.
The gain grows with severity. At severity 3, the mAP of MV2DFusion and BEVFusion improves by 22.7 and 36.5 under spatial misalignment and by 17.3 and 16.9 under temporal misalignment (\cref{fig:accuracy}).
Spatial misalignment only moves the points and can be undone. Under temporal misalignment, the observation of the current moment is missing, and the RA is lower.

\textbf{Comparison with other methods.}
After correction, both detectors exceed all leaderboard methods in \cref{tab:main} in spatial and temporal RA.
Among these methods, CMT has the highest spatial RA (0.809) and shares the highest temporal RA (0.788) with UniBEV.
BEVFusion is below CMT, the strongest leaderboard method, before correction, and exceeds it by 0.172 and 0.086 afterwards.

\textbf{Clean data and other corruptions.}
The clean NDS of both detectors is unchanged, and the average RA over the other eight corruptions changes by at most 0.001.
The largest drop occurs for LiDAR beam reduction, with 0.005 on MV2DFusion and 0.008 on BEVFusion.

\subsection{Analysis of Spatial Correction}
\label{sec:spa}

\begin{table}[t]
\centering
\footnotesize\setlength{\tabcolsep}{3pt}
\begin{tabular*}{\linewidth}{@{\extracolsep{\fill}}lccccc@{}}
\toprule
 & \multicolumn{4}{c}{mAP} & \\
\cmidrule(lr){2-5}
Method & Clean & Sev.~1 & Sev.~2 & Sev.~3 & RA \\
\midrule
Original model & 73.0 & 64.9 & 56.1 & 48.7 & 0.837 \\
Misalignment aug. & 72.4 & 67.6 & 62.1 & 57.3 & 0.901 \\
KISS-ICP (keyframe) & 72.9 & 65.2 & 58.6 & 52.2 & 0.879 \\
KISS-ICP (majority) & 72.9 & \textbf{72.0} & 65.5 & 48.8 & 0.908 \\
Box optimization & 73.0 & 60.1 & 55.3 & 51.8 & 0.851 \\
ICP + BEVCalib & 73.0 & 65.3 & 57.6 & 51.2 & 0.875 \\
\ours (largest group) & 73.0 & 71.9 & 64.4 & 46.4 & 0.896 \\
\textbf{\ours} & 73.0 & \textbf{72.0} & \textbf{71.7} & \textbf{71.4} & \textbf{0.991} \\
\bottomrule
\end{tabular*}
\caption{\textbf{Spatial misalignment with MV2DFusion.}}
\label{tab:spatial}
\end{table}

\begin{table}[t]
\centering
\footnotesize\setlength{\tabcolsep}{3pt}
\begin{tabular*}{\linewidth}{@{\extracolsep{\fill}}lcccccc@{}}
\toprule
 & & & & & \multicolumn{2}{c}{2\m, keyframe} \\
\cmidrule(l){6-7}
Method & 0.25\m & 0.5\m & 1\m & 2\m & correct & wrong \\
\midrule
Original model & 70.9 & 66.1 & 58.7 & 56.1 & 62.1 & 48.7 \\
KISS-ICP (keyframe) & 71.0 & 66.3 & 59.8 & 58.6 & 70.9 & 43.9 \\
KISS-ICP (majority) & 70.9 & 68.7 & 65.3 & 65.5 & 67.4 & 63.1 \\
\textbf{\ours} & 71.0 & \textbf{71.3} & \textbf{71.3} & \textbf{71.7} & \textbf{71.8} & \textbf{71.7} \\
\bottomrule
\end{tabular*}
\caption{\textbf{mAP of MV2DFusion at different misalignment magnitudes.} The last two columns split the 2\m frames by whether the keyframe is correct.}
\label{tab:magnitude}
\end{table}

\begin{figure}[t]
\centering
\includegraphics[width=\linewidth]{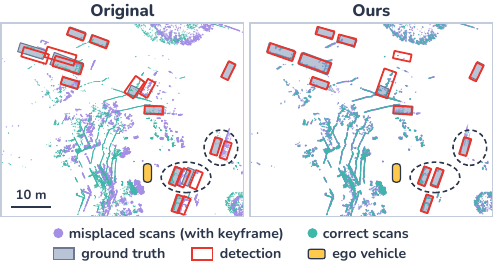}
\caption{\textbf{Detections of MV2DFusion at spatial severity 3.} Seven of the ten scans are misplaced (purple), including the keyframe. The original model stacks the two groups and detects the same vehicle twice (dashed circles). \ours selects the three correct scans (green) and aligns the others to them. The frame is randomly drawn from those with a correct selection. We show non-ground points and vehicle boxes scoring at least 0.3.}
\label{fig:spatial}
\end{figure}

\textbf{Comparison with other methods.}
Only \ours stays close to clean accuracy at all three severities (\cref{tab:spatial}).
With the keyframe as reference, KISS-ICP moves the other scans to the wrong position whenever the keyframe is misplaced.
The majority reference matches \ours at severity 1. At severity 3, each scan is misplaced with probability 60\%, misplaced scans often form the majority, and the mAP falls to 48.8.
Box optimization and BEVCalib are limited by the pose estimation error discussed in \cref{sec:est}.

\textbf{Effect of selection.}
We keep registration and grouping unchanged and choose the group with the most scans instead.
The two rules perform almost the same at severity 1 (71.9 and 72.0). At severity 3, the largest group reaches only 46.4, below the original model, and selection with cross-modal evidence is 25.0 higher.

\textbf{Correct and wrong keyframes.}
KISS-ICP with the keyframe reference reaches 70.9 when the keyframe is correct, close to the 71.8 of \ours (\cref{tab:magnitude}). It falls to 43.9 when the keyframe is misplaced, and \ours still reaches 71.7.
In \cref{fig:spatial}, the keyframe and the majority are both wrong, but the images identify the correct scans.

\textbf{Misalignment magnitude.}
From 0.5\m to 2\m, the mAP of \ours stays between 71.3 and 71.7.
It exceeds the better KISS-ICP variant by 2.6, 6.0, and 6.2, and all 95\% confidence intervals exclude zero.
The grouping threshold protects clean data. Without this limit, KISS-ICP improves from 71.0 to 71.5 (keyframe) and from 70.9 to 72.0 (majority) at 0.25\m, but its clean mAP falls to 72.7, compared with 73.0 for the original model. \ours keeps the limit and reaches 71.0 at 0.25\m.

\textbf{Consistency of the perturbations.}
\ours is stable whether or not all misplaced scans share the same perturbation.
Over the six conditions from 0.5\m to 2\m, its lowest mAP is 70.8, compared with 65.3 for KISS-ICP (majority).
With identical perturbations, both the median and the 90th percentile of the number of candidates are 2, and the wrong group easily forms the majority.
With different perturbations, the median is 4--5, the correct group is usually the largest, and majority selection suffices. The two are then on par at 1\m and 2\m (72.3 vs.\ 72.4, 72.5 vs.\ 72.5), and KISS-ICP is higher at 0.5\m (72.7 vs.\ 70.8).

\textbf{Effect of registration validation.}
Without validation, the mAP at spatial severity 3 is unchanged (71.4), but the mAP under severity-3 snow falls from 38.2 to 35.8, against 38.3 for the original model.
Noise points in snow lower the overlap between scans and trigger unnecessary registration. Validation rejects the wrong registrations triggered by snow noise.

\subsection{Analysis of Temporal Correction}
\label{sec:tem}

\begin{table}[t]
\centering
\footnotesize\setlength{\tabcolsep}{3pt}
\begin{tabular*}{\linewidth}{@{\extracolsep{\fill}}lccccc@{}}
\toprule
 & \multicolumn{4}{c}{mAP} & \\
\cmidrule(lr){2-5}
Method & Clean & Sev.~1 & Sev.~2 & Sev.~3 & RA \\
\midrule
Original model & 73.0 & 63.1 & 48.7 & 35.5 & 0.800 \\
Misalignment aug. & 72.4 & 65.3 & 52.2 & 37.1 & 0.828 \\
\midrule
Single-frame threshold & 72.9 & 65.0 & 53.8 & 39.2 & 0.834 \\
w/o cross-modal observation & 73.0 & 65.8 & 56.6 & 46.7 & 0.863 \\
w/o image repetition & 73.0 & 66.6 & 59.0 & 50.8 & 0.883 \\
\textbf{\ours (full)} & 73.0 & \textbf{67.2} & \textbf{60.3} & \textbf{52.8} & \textbf{0.893} \\
\bottomrule
\end{tabular*}
\caption{\textbf{Temporal misalignment with MV2DFusion.} The last four rows include spatial correction.}
\label{tab:temporal}
\end{table}

\textbf{Comparison with other methods.}
Misalignment augmentation and the single-frame threshold improve the RA of the original model by only about 0.03, and the full method raises it from 0.800 to 0.893 (\cref{tab:temporal}).
The advantage grows with severity. Compared with the single-frame threshold, the mAP is higher by 2.2, 6.5, and 13.6 at severities 1, 2, and 3, and stays at 73.0 on clean data.
At higher severities, more sensors are late for several frames in a row.
The single-frame threshold only checks whether the current data repeat the previous frame. It declares the LiDAR late if $e_{01}<\taud$ at 1\,m/s or faster, and a camera late if its image repeats. While a sensor stays late, its data still change from frame to frame and the check fails.
The full method accumulates observations over frames and sensors.
At severity 3, the single-frame threshold detects almost none of the sensors that stay late. The full method detects 68\% of such LiDAR frames and 33\% of such camera frames. On current data, its false alarm rates are only 4.0\% and 0.9\%.

\textbf{Effect of the observations.}
Without the cross-modal observation, the RA drops to 0.863 and the mAP at severity 3 drops from 52.8 to 46.7.
A camera that stays late no longer repeats its image and is found only by comparison with the LiDAR. Without image repetition, the RA is still 0.883. Most of the gain therefore comes from the other two observations.

\textbf{Effect of state errors.}
We replace the inferred states with the true ones and keep everything else unchanged. For the LiDAR, the true state is the one that brings the keyframe closer to its correct pose after spatial correction.
The mAP increases by only 0.5, 1.2, and 1.0 at the three severities. The RA rises from 0.893 to 0.900.
At severity 3, true LiDAR states alone add 1.2. True camera states alone add 0.3, and the confidence interval includes zero.
Most of the remaining gap to clean accuracy comes from the missing current observations, which compensation and masking do not restore.

\subsection{Comparison with Augmented Training}
\label{sec:aug}

Augmented training sees the same types and magnitudes of misalignment as the test. It remains below \ours under both and lowers the clean mAP by 0.6 (\cref{tab:main,tab:spatial}).
Applying \ours to the augmented model raises the spatial and temporal RA from 0.901 and 0.828 to 0.996 and 0.902.
Once \ours is in use, augmentation adds only 0.005 and 0.009, and the mRA is almost unchanged.
On MV2DFusion, input correction outperforms fine-tuning and preserves clean accuracy.

\subsection{Runtime}
\label{sec:time}

\begin{table}[t]
\centering
\footnotesize\setlength{\tabcolsep}{3pt}
\begin{tabular*}{\linewidth}{@{\extracolsep{\fill}}lcccc@{}}
\toprule
 & \multicolumn{2}{c}{MV2DFusion} & \multicolumn{2}{c}{BEVFusion} \\
\cmidrule(lr){2-3}\cmidrule(l){4-5}
Condition & detector & added & detector & added \\
\midrule
Clean & 239 & 60 (68) & 154 & 80 (86) \\
Spatial, severity 3 & 241 & 455 (551) & 153 & 602 (692) \\
Temporal, severity 3 & 242 & 305 (796) & 156 & 240 (835) \\
\bottomrule
\end{tabular*}
\caption{\textbf{Runtime per frame.} Values are in ms, as median (90th percentile). For BEVFusion, added time covers its 2D detector, not image loading.}
\label{tab:runtime}
\end{table}

On clean data, the quick check skips registration and selection, and the added time is 60 to 80\,ms (\cref{tab:runtime}).
At spatial severity 3 with MV2DFusion, registration takes about 150 of the 455\,ms and detection for the hypotheses about 216\,ms, and all other steps take about 90\,ms.
Under temporal misalignment, the main cost is one more detector pass after compensation or masking.

%% file: sec/6_conclusion.tex
\section{Conclusion}
\label{sec:conclusion}

The reliability of object-level cross-modal evidence depends on how it is used. Fitting a 6-DoF pose to the boxes shifts correct point clouds. Comparing a few candidates reliably picks the correct scans.
\ours uses it only for discrete selection and obtains continuous corrections from scan registration or ego motion.
Without training, it almost eliminates the accuracy loss from spatial misalignment in MultiCorrupt on two detectors, and improves the mAP by about 17 at the highest temporal severity.
On MV2DFusion, it outperforms fine-tuning with misaligned data and further improves the fine-tuned model.

\textbf{Limitations.}
Spatial correction relies on differences between scans. It cannot detect an error shared by all scans, does not correct errors below the grouping threshold, and is less accurate with many close candidates.
Temporal correction does not recover the displacement of moving objects or the current view of a late camera.
At the highest spatial severity, it adds 0.46 to 0.60\,s per frame, which is not yet real-time.
We test synthetic spatial and temporal misalignment separately, not combined errors or real sensor failures.

\section*{LLM Usage Statement}
During the preparation of this manuscript, the authors used Claude and Codex to improve language, to translate the Chinese draft into English, and to write code.
All reported measurements come from running the evaluated models on the benchmark data, and none were generated by a language model.
The authors reviewed and edited all content and take full responsibility for the accuracy and integrity of the work.\par